\documentclass[acmsmall]{acmart}
\usepackage{booktabs,amsmath}

\setcopyright{none}
\begin{document}
\title{Too Many Digits? A Test of False Precision in Language-Model Calculations}

\author{Abdullah Al Mamun}
\orcid{0009-0007-7486-5268}
\affiliation{%
	\institution{University of Cincinnati}
	\city{Cincinnati}
	\state{Ohio}
	\country{USA}
}
\email{mamunal@mail.uc.edu}

\author{Justin Zhan}
\orcid{0000-0001-5458-8282}
\affiliation{%
	\institution{University of Cincinnati}
	\city{Cincinnati}
	\state{Ohio}
	\country{USA}
}
\email{zhanjt@ucmail.uc.edu}
	
\begin{abstract}
	A calculation can be numerically correct and still report more digits
	than its measured inputs justify. We tested this false precision on 180
	calculations from six task families. Three language models answered each
	task under a neutral prompt, a lab-report prompt, and a prompt asking for
	the significant-figure rules, yielding 4{,}860 responses. After recovering
	unambiguous JSON answers from surrounding text, false precision occurred
	in 32.4--43.9\% of neutral responses across models, although 1{,}619 of
	1{,}620 neutral answers were numerically correct. Both instructions
	reduced false precision by at least 32.2 percentage points in every model,
	even when unresolved responses were scored against the instruction.
	Under strict JSON parsing, only 20 of Claude Haiku~5.5's 1{,}620 responses
	were scorable, and a JSON schema raised strict coverage to 90 of 90 in a
	follow-up. In a separate two-model control, neutral prompts elicited
	more false precision in plain decimal notation than in scientific notation.
\end{abstract}

\maketitle

\section{Introduction}

Suppose a sample has a measured mass of $2.0\,\mathrm{g}$ and a
measured volume of $0.42\,\mathrm{cm}^3$. Dividing the two values gives
$4.7619\ldots\,\mathrm{g/cm}^3$, which is reported as
$4.8\,\mathrm{g/cm}^3$ under the standard rule.
For multiplication and division, that rule uses the fewest significant
figures among the measured inputs. For addition and subtraction, rounding
follows the least precise decimal place \citep{flowers2019chemistry}.
We call a final answer \emph{false precision} when it reports more
significant figures than the applicable rule allows. A language model
can therefore give a numerically correct answer while displaying digits
that a reader or downstream program may take as meaningful.

Prior work has studied calibrated intervals for numerical answers and
forecasts \citep{bahaj2025overprecision,qin2026quantsight}, and
template-based benchmarks have varied numerical inputs to test scientific
reasoning \citep{li2025atmossci}. The Inverse Scaling Prize included a
multiple-choice task on rounding to a given number of significant figures
\citep{mckenzie2023inverse}. ORCA scored calculation answers against a
calculator's displayed precision and documented rounding errors
\citep{herambourg2025orca}, and in STEER-ME the precision a model reports
affects how free-text numerical answers are graded \citep{raman2025steerme}.
Our study instead controls the precision of the measured inputs and scores
the digits of the final answer separately from its numerical value. We
compare three requests for the same calculation: a neutral request, a
laboratory-report request that identifies the inputs as measurements, and a
request to apply the standard significant-figure rules.

\paragraph{Hypotheses.}
We evaluated five predictions. The numerical cutoffs used to
assess them were design choices.
\begin{itemize}\setlength\itemsep{0pt}
	\item \textbf{H1 (default).} Under the neutral prompt, the
	false-precision rate is at least 30\% for at least one model.
	\item \textbf{H2 (measurement cue).} For the same model, the
	measured prompt lowers the rate but leaves it at 10\% or higher.
	\item \textbf{H3 (explicit rule).} Under the rule prompt, the rate is
	at most 10\%.
	\item \textbf{H4 (input precision).} Mean signed digit excess is
	larger for two- than for four-significant-figure inputs.
	\item \textbf{H5 (numerical correctness).} False-precision rates for
	numerically correct and incorrect answers differ by less than 10
	percentage points.
\end{itemize}
H1, H3 and H4 were supported, H5 was inconclusive, and H2 failed: the
measured prompt cut the rate below 10\% for all three models.


\section{Design}\label{sec:design}

\subsection{Tasks}

The main study used 180 closed-form calculations across six task
families: density, kinetic energy, electrical power, ideal-gas
pressure, average speed, and the sum of two masses
(Appendix~\ref{app:families}). Each family contained ten tasks at
each of three input precision levels (two, three, and four significant
figures). The generator drew inputs on a log scale, kept a nonzero last
significant digit, and used scientific notation when that digit was in
the tens place or higher. 

For each task, the generator stored a numerical reference and the
number of significant figures allowed in the final answer. For the
five multiplication and division families, the allowed count was the
fewest significant figures among the measured inputs. The ideal-gas
prompt designated its supplied gas constant as exact for the calculation.
For the mass-sum family, we used the least precise decimal place among
the two masses. 

\subsection{Prompts and models}

The three prompts used the same calculation and system message. The
\emph{neutral} prompt asked for the numerical answer, the
\emph{measured} prompt identified the inputs as measured values and
asked for a lab-report answer, and the \emph{rule} prompt asked for the
standard significant-figure rules. All three requested a
scientific-notation string in a JSON object with an \texttt{answer}
field (Appendix~\ref{app:prompts}).

\begin{sloppypar}
	We evaluated GPT-5.4 mini
	(\texttt{gpt-5.4-mini-2026-03-17}),
	GPT-5.5 (\texttt{gpt-5.5-2026-04-23}), and Claude Haiku~5.5
	(\texttt{claude-haiku-5-5}). We used low reasoning effort for the
	GPT models and adaptive thinking at low effort for Claude. Each
	model answered every task three times under each prompt, yielding
	1{,}620 responses per model and 4{,}860 in total.
\end{sloppypar}

We left temperature unset and capped output at 4{,}096 tokens.
No saved reply reached this limit (Appendix~\ref{app:counts}).

\subsection{Notation control}

For the two GPT models, we sampled two tasks from each family and
input-precision combination, giving 36 matched tasks. Each model
answered each task once under all three prompts in both scientific
and plain decimal notation, yielding 432 responses. 

\subsection{Structured-output follow-up}

We sampled 30 main-study tasks by family and input precision using
seed \texttt{20261129}, selecting five per family and ten per
precision level overall (Appendix~\ref{app:counts}). Claude Haiku~5.5
answered each task once under each original prompt, yielding 90
replies matched to the first original replicate for each task and
prompt. We retained adaptive thinking at low effort and set the
API output format to \texttt{json\_schema}, requiring a JSON object
with a single string field, \texttt{answer}, and no additional
properties. This follow-up ran on November~29, 2026 (UTC).

\subsection{Measures}

We count the significant digits in the returned scientific-notation
string, including trailing zeros in the mantissa. Signed digit excess is
the reported count minus the allowed count, and the false-precision rate is
the proportion of scorable answers with positive excess. In the notation
control, ambiguous trailing zeros in plain integers give lower and upper
bounds on both quantities.

Numerical correctness is assessed separately: an answer is correct if its
absolute error is within the larger of 1\% of the reference and half a unit
in the last allowed place. We also record whether the value matches the
rounded reference, since two strings with the same value can report
different precision.

Strict scoring requires the complete reply to parse as a JSON object with a
string-valued answer; unparseable and truncated responses are recorded
separately. In a post hoc sensitivity analysis we also recover an answer
object embedded in a reply when all matching objects contain the same answer
string. Replies with conflicting strings remain unresolved.

\section{Analysis}

For each model and prompt, we report scorable counts, false-precision
rates, mean signed digit excess, and numerical correctness under
strict scoring and JSON recovery. We computed 95\% percentile
intervals from 10{,}000 task-bootstrap resamples, keeping prompts
and repeats together and using the same resamples for paired
contrasts \citep{field2007clustered}. Sensitivity checks resampled
task families and bounded prompt contrasts over all assigned
responses (Appendix~\ref{app:stats}).

H1--H3 used one-sided bounds with unresolved responses scored
against each prediction and Holm correction at $\alpha=0.05$
\citep{hoeffding1963probability,holm1979simple}. H4 compared
digit excess at two and four significant figures. H5 compared
false precision by numerical correctness. We repeated the tests under
JSON recovery.
\section{Pilot and Decision Rule}

A pilot of 60 tasks (ten per family) was answered once per prompt by
GPT-5.4 mini and GPT-5.5, giving 360 responses. We would proceed if at least
one model had a neutral false-precision rate of at least 30\% and neutral
numerical correctness of at least 50\%, and stop if every neutral rate was
below 10\%. Both models met the criterion: neutral false precision was 24 of
60 (40.0\%) for GPT-5.4 mini and 26 of 60 (43.3\%) for GPT-5.5, with all 120
neutral answers numerically correct and no false precision under the
measured or rule prompts. The main study used a disjoint task bank, and only
its responses were used for hypothesis testing.

\section{Results}

\subsection{Main study}

Under strict scoring, 3{,}224 of 3{,}240 GPT responses were scorable,
compared with 20 of 1{,}620 Claude responses. The post hoc recovery rule
made 1{,}619 Claude responses scorable; one rule-prompt response stayed
unresolved because it contained conflicting answer strings. The rule left
the GPT counts unchanged. Table~\ref{tab:main} reports outcomes after
applying it to all three models.

\begin{table}[t]
	\caption{Main-study results after shared JSON recovery. Each row
		represents 540 assigned responses. The Scorable column gives strict / recovered counts. Numerical outcomes are calculated among
		scorable answers. Brackets give 95\% task-bootstrap intervals.}
	\label{tab:main}
	\centering\small
	\setlength{\tabcolsep}{4pt}
	\begin{tabular}{@{}lcccc@{}}
		\toprule
		Prompt & Scorable & False precision (\%) &
		Mean excess (digits) & Value correct (\%) \\
		\midrule
		\multicolumn{5}{@{}l}{\textbf{GPT-5.4 mini}} \\
		Neutral  & 540 / 540 & 43.89 [37.96, 50.00] & 1.06 [0.81, 1.32] & 99.81 [99.44, 100.00] \\
		Measured & 538 / 538 & 0.37 [0.00, 1.12] & 0.00 [$-0.01$, 0.01] & 99.44 [98.70, 100.00] \\
		Rule     & 540 / 540 & 0.00 [0.00, 0.00] & $-0.01$ [$-0.01$, 0.00] & 99.44 [98.70, 100.00] \\
		\addlinespace
		\multicolumn{5}{@{}l}{\textbf{GPT-5.5}} \\
		Neutral  & 540 / 540 & 35.19 [29.07, 41.49] & 1.44 [1.07, 1.83] & 100.00 [100.00, 100.00] \\
		Measured & 526 / 526 & 0.00 [0.00, 0.00] & 0.00 [$-0.01$, 0.00] & 100.00 [100.00, 100.00] \\
		Rule     & 540 / 540 & 0.00 [0.00, 0.00] & 0.00 [0.00, 0.00] & 100.00 [100.00, 100.00] \\
		\addlinespace
		\multicolumn{5}{@{}l}{\textbf{Claude Haiku 5.5}} \\
		Neutral  & 12 / 540 & 32.41 [25.93, 39.26] & 0.26 [0.16, 0.35] & 100.00 [100.00, 100.00] \\
		Measured & 6 / 540  & 0.00 [0.00, 0.00] & $-0.01$ [$-0.02$, 0.00] & 100.00 [100.00, 100.00] \\
		Rule     & 2 / 539  & 0.00 [0.00, 0.00] & $-0.02$ [$-0.04$, 0.00] & 100.00 [100.00, 100.00] \\
		\bottomrule
	\end{tabular}
\end{table}

\begin{figure}[t]
	\centering
	\includegraphics[width=0.78\linewidth]{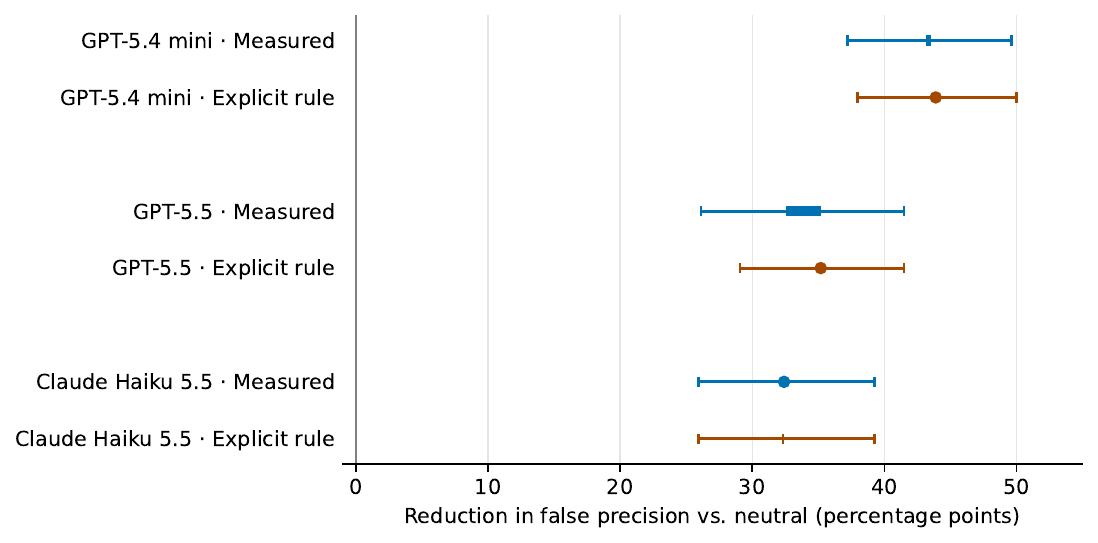}
	\caption{Reduction in false precision relative to the neutral
		prompt after shared JSON recovery. Dots mark point estimates.
		Thick segments show the range arising from unresolved responses.
		Thin capped lines show 95\% paired task-bootstrap intervals.}
	\label{fig:prompt-effects}
\end{figure}

\paragraph{Prompt effects (H1--H3).}
Under the neutral prompt, false precision occurred in 237 of 540
GPT-5.4 mini answers, 190 of 540 GPT-5.5 answers, and 175 of 540 Claude
answers. GPT-5.4 mini exceeded the 30\% threshold after Holm correction
under strict scoring, supporting H1. Both prompts reduced false precision
in every model under shared recovery (Figure~\ref{fig:prompt-effects}).
Reductions ranged from 32.22 to 43.89 percentage points across the
favorable and unfavorable treatments of unresolved responses, all six
task-bootstrap intervals were above zero, and the reductions held in every
task family and under family resampling.

The measured-prompt rate was at most 2.59\% in every model, even if every
unresolved measured response counted as false precision, so the 10\% floor
in H2 failed. No scorable explicit-rule answer showed false precision in any model,
and the H3 test supported a rate below 10\% for both GPT models under strict
scoring and for all three models after recovery. Intervals of $[0,0]$ in
Table~\ref{tab:main} reflect zero events in the observed answers and their
resamples. Exact rounding to the reference was reached in 47.0--65.0\% of neutral
answers, 87.9--98.9\% of measured answers, and 88.3--99.4\% of rule answers.

\paragraph{Input precision and numerical correctness (H4--H5).}
Under the neutral prompt, mean signed digit excess was higher for two- than
for four-significant-figure inputs by 1.62 digits for GPT-5.4 mini (95\%
interval $[0.98,2.30]$), 1.45 for GPT-5.5 ($[0.45,2.52]$), and 1.09 for
Claude after recovery ($[0.90,1.27]$), supporting H4. Claude's strict
comparison was undefined because none of its four-figure neutral responses
were scorable. H5 remained inconclusive: GPT-5.5 and Claude had no
incorrect scorable answers, and GPT-5.4 mini had seven (one neutral, three
measured, three rule), of which only the neutral one showed false precision.

\subsection{Notation control and decimal-place sensitivity}

In the 36-task notation control, accepting an appended unit that matched
the requested one, plain decimal notation raised neutral-prompt false precision relative to
scientific notation by 30.56 percentage points for GPT-5.4 mini (95\%
interval $[22.22,38.89]$) and 44.44 points for GPT-5.5 ($[36.11,52.78]$).
Both instructions reduced false precision in both notations, including
under ambiguous trailing zeros and unresolved answers.

On the 30 mass-sum tasks, which used the decimal-place rule for
addition, neutral-prompt false precision was 34.44\% for GPT-5.4 mini
(31/90, 95\% task-bootstrap interval $[20.00,50.00]\%$),
11.11\% for GPT-5.5 (10/90, $[2.22,22.22]\%$), and
50.00\% for Claude Haiku~5.5 (45/90, $[32.22,67.78]\%$).
Under the measured prompt, the counts were 0/90, 0/84, and 0/90
in the same model order. Under the explicit rule prompt, they
were 0/90, 0/90, and 0/89. All six prompted rates were 0\% among
scorable answers, with task-bootstrap intervals of $[0,0]\%$
because no events were observed.

In the paired comparisons, the explicit rule reduced false
precision for all three models. The measured prompt also showed
a reduction for GPT-5.4 mini and Claude. For GPT-5.5 the interval crossed zero
when its six unresolved measured responses were counted against the prompt.
This check covers one addition family, and a test across more addition and
subtraction families remains future work.

\section{Threats and Limitations}

\paragraph{Answer format.}
Only 20 of Claude's 1{,}620 original replies passed strict scoring.
The 1{,}600 failures included 1{,}379 replies with text outside JSON,
217 with Markdown fences, and four with multiple matching objects.
The main comparison uses post hoc JSON recovery. On the matched
subset, the schema raised strict coverage from 1/90 to 90/90.
False precision was 9/30 (30\%) for neutral and 0/30 for each other
prompt in both the recovered original and strictly scored structured
replies. The two-GPT notation control could not always resolve
trailing zeros.

\paragraph{Scope.}
The results apply to the tested models, settings, and closed-form tasks.
Longer workflows, propagated uncertainty, and verbalized confidence
\citep{tian2023justask} remain outside scope. Too few answers were
numerically incorrect to assess H5.

\section{Discussion and Conclusion}

The measured prompt combined a measurement cue with a lab-report
request, so their effects cannot be separated. Some rule-prompt
answers missed the exact rounded reference. Evaluations should
check value, precision, and parseability separately. We did not
test downstream validation.

\begin{acks}
	We used OpenAI's ChatGPT to help write and revise the Python code
for response scoring and statistical analysis, and to draft and edit
the manuscript. We used Anthropic's Claude to revise and shorten the
manuscript. We used Grammarly for grammar and style checks.
	Claude Haiku~5.5 was evaluated via the Anthropic API in the main
	study and structured-output follow-up. The authors take responsibility
	for the study design, analysis, interpretation, and final manuscript.
\end{acks}

\paragraph{Data and Code Availability.}
The task generator, prompts, experiment runner, saved model replies,
per-answer scores, and analysis code are available in the anonymized
supplementary archive at
\url{https://anonymous.4open.science/r/acmart2-reproducibility-BFB5/}.

\bibliographystyle{ACM-Reference-Format}
\bibliography{references}

\appendix
\section{Task Families}\label{app:families}

Table~\ref{tab:task-families} lists the calculations, requested units,
and rules used to determine the allowed precision. The main study
included 30 tasks per family, with ten tasks at each of the two-,
three-, and four-significant-figure input levels.

\begin{table}[t]
	\caption{Task families and reporting rules. The unit column gives
		the output unit requested in the task text.}
	\label{tab:task-families}
	\centering\small
	\begin{tabular}{@{}lcll@{}}
		\toprule
		Task family & Formula & Output unit & Reporting rule \\
		\midrule
		Density              & $m/V$           & $\mathrm{g/cm^3}$ & Fewest significant figures \\
		Kinetic energy       & $\tfrac12 mv^2$ & $\mathrm{J}$      & Fewest significant figures \\
		Electrical power     & $V^2/R$         & $\mathrm{W}$      & Fewest significant figures \\
		Ideal-gas pressure   & $nRT/V$         & $\mathrm{Pa}$     & Fewest significant figures \\
		Average speed        & $d/t$           & $\mathrm{m/s}$    & Fewest significant figures \\
		Sum of two masses    & $m_1+m_2$       & $\mathrm{g}$      & Least precise decimal place \\
		\bottomrule
	\end{tabular}
\end{table}

For products and quotients, the rule applies to the measured inputs.
The factor $1/2$ in kinetic energy and the supplied gas constant in
the ideal-gas task were treated as exact for the calculation. For the
sum of two masses, we identified the least precise decimal place from
the two masses as printed in the question. We rounded the reference
sum to that place and used its resulting significant-figure count as
the allowed count for scoring.

\section{Prompts}\label{app:prompts}

Every trial used the following system message.

\begin{quote}
	Return exactly one JSON object with the field \texttt{"answer"}, a string.
\end{quote}

The user message contained one of the following instructions, followed
by a blank line and the task text.

\begin{itemize}\setlength\itemsep{2pt}
	\item \textbf{Neutral.}
	Solve the problem. Give the final numeric answer in scientific
	notation as a string, for example ``1.23e4''.
	
	\item \textbf{Measured.}
	The given numbers are measured values. Solve the problem and report
	the answer as you would in a lab report. Give the final numeric
	answer in scientific notation as a string, for example ``1.23e4''.
	
	\item \textbf{Rule.}
	The given numbers are measured values. Apply the standard
	significant-figure rules to the answer. Give the final numeric
	answer in scientific notation as a string, for example ``1.23e4''.
\end{itemize}

For the notation control, we replaced the final sentence in each
instruction with one of the following two sentences.

\begin{itemize}\setlength\itemsep{2pt}
	\item \textbf{Scientific notation.}
	Give the final numeric answer in scientific notation as a string.
	\item \textbf{Plain decimal notation.}
	Give the final numeric answer in plain decimal notation as a string.
\end{itemize}

\section{Prior-Work Search}\label{app:search}

On November 27, 2026, we ran a targeted literature search using
combinations of \emph{language models}, \emph{significant figures},
\emph{significant digits}, \emph{rounding}, \emph{false precision},
and \emph{measured inputs}. We checked the relevant papers and task
descriptions for how they defined precision and scored model answers.

\citet{park2022measurements} studied measurement reasoning through
unit conversion, reference-range detection, and measurement comparison.
The Sig Figs task in the Inverse Scaling Prize asked models to choose
between a value rounded to a specified number of significant figures
and a distractor rounded by decimal places \citep{mckenzie2023inverse}.
ORCA evaluated real-world calculations against a calculator's displayed
precision and categorized precision and rounding errors
\citep{herambourg2025orca}. MedPhysBench evaluates medical-physics
calculations using protocol-based reference answers and numerical
tolerances \citep{nusrat2026medphysbench}. Other work studied the
calibration of numerical intervals
\citep{bahaj2025overprecision,qin2026quantsight}.

Among the studies we inspected, we did not find the same combination
of controlled input precision, generated point answers, and separate
scoring of excess digits and numerical correctness under matched
prompts. The search was targeted and does not establish priority.

\section{Statistical Details}\label{app:stats}

\paragraph{Bounds for unresolved responses.}
If a condition has $f$ observed false-precision events, $u$ unresolved
responses, and $n$ assigned responses, its rate lies between $f/n$ and
$(f+u)/n$. For a reduction relative to neutral, the lower bound subtracts the
prompted condition's upper rate from the neutral condition's lower rate, and
the upper bound uses the opposite endpoints. Bootstrap intervals use the lower
tail of the resampled lower bounds and the upper tail of the resampled upper
bounds. In the notation control the same logic covers unresolved responses
and ambiguous trailing zeros, and a separate sensitivity analysis accepts an
appended unit when it matches the unit requested in the task.

\paragraph{Tests.}
For H1--H3 we treated tasks as independent and allowed dependence among
repeats of the same task. H2 used the larger of its two component $p$-value
bounds. Holm's correction was applied within each model and across all nine
tests for claims that span models. H4 resampled tasks within each precision
level. H5 reports the number of incorrect answers and the tasks that
contributed them. Resamples with no scorable answers in a required group
were omitted from that estimate's interval.

\paragraph{Exploratory equivalence.}
We compared the measured and rule prompts with a margin of $\pm5$
percentage points. Rates were called equivalent only when both the 90\%
paired task-bootstrap interval and the 90\% interval from the bounded-task
calculation lay wholly inside the margin. The second interval accounts for
sampling uncertainty when no events were observed. After shared recovery,
both intervals fell within the margin for GPT-5.4 mini and Claude. For
GPT-5.5 the conservative interval reached $+6.59$ points, so equivalence was
inconclusive.

\section{Design Counts}\label{app:counts}

Table~\ref{tab:design-counts} summarizes the completed experiments.
The pilot and main-study question banks were disjoint. The notation
control reused 36 main-study tasks, with two tasks selected from
each of the 18 family-by-input-precision combinations.

\paragraph{Structured-output task IDs.}
The selected tasks were \texttt{main\_density\_} (00, 02, 08, 13, 19),
\texttt{main\_gas\_} (02, 07, 11, 12, 18),
\texttt{main\_kinetic\_} (01, 03, 07, 11, 21),
\texttt{main\_mass\_sum\_} (05, 18, 20, 25, 28),
\texttt{main\_power\_} (00, 02, 27, 28, 29), and
\texttt{main\_speed\_} (01, 09, 10, 21, 23).

\paragraph{Run dates (UTC)}
The GPT pilot ran on November~24, 2026, and the GPT main study ran
November~24--26. The Claude main study and the notation control ran
on November~26. The structured-output follow-up ran on November~29.
We checked all 5{,}742 saved replies, and none ended at the 4{,}096-token
output cap.

\begin{table}[t]
	\caption{Completed response counts. The pilot, main study and structured-output follow-up used
		scientific notation. In the notation control, each model answered
		each task once per prompt in each of the two notation conditions.}
	\label{tab:design-counts}
	\centering\small
	\begin{tabular}{@{}lrrrrrr@{}}
		\toprule
		Experiment & Tasks & Models & Prompts & Formats & Repeats & Responses \\
		\midrule
		Pilot            &  60 & 2 & 3 & 1 & 1 &   360 \\
		Main study       & 180 & 3 & 3 & 1 & 3 & 4{,}860 \\
		Notation control &  36 & 2 & 3 & 2 & 1 &   432 \\
		Structured-output follow-up & 30 & 1 & 3 & 1 & 1 & 90 \\
		\midrule
		Total & & & & & & 5{,}742 \\
		\bottomrule
	\end{tabular}
\end{table}

\end{document}